\PassOptionsToPackage{hyphens}{url}
\documentclass{article}
\usepackage[dblblindworkshop, final]{neurips_2026}
\workshoptitle{Child Safety in AI}
\usepackage[utf8]{inputenc}
\usepackage[T1]{fontenc}
\usepackage{hyperref}
\hypersetup{hidelinks}
\usepackage{url}
\usepackage{booktabs}
\usepackage{longtable}
\usepackage{array}
\usepackage{amsfonts}
\usepackage{nicefrac}
\usepackage{microtype}
\usepackage{graphicx}
\usepackage{float}
\usepackage{xcolor}
\usepackage{fvextra}
\RecustomVerbatimEnvironment{verbatim}{Verbatim}{breaklines=true,breakanywhere=true,fontsize=\footnotesize}
\makeatletter\@beginparpenalty=10000\makeatother
\definecolor{edicol}{HTML}{A3402F}

\usepackage{calc}

\usepackage{etoolbox}
\makeatletter
\patchcmd\longtable{\par}{\if@noskipsec\mbox{}\fi\par}{}{}
\makeatother

\newcounter{none}

\makeatletter
\newsavebox\pandoc@box
\providecommand*\pandocbounded[1]{%
  \sbox\pandoc@box{#1}%
  \Gscale@div\@tempa{\textheight}{\dimexpr\ht\pandoc@box+\dp\pandoc@box\relax}%
  \Gscale@div\@tempb{\linewidth}{\wd\pandoc@box}%
  \ifdim\@tempb\p@<\@tempa\p@\let\@tempa\@tempb\fi%
  \ifdim\@tempa\p@<\p@\scalebox{\@tempa}{\usebox\pandoc@box}%
  \else\usebox{\pandoc@box}%
  \fi%
}
\makeatother

\usepackage{newunicodechar}
\newunicodechar{κ}{\ensuremath{\kappa}}
\newunicodechar{α}{\ensuremath{\alpha}}
\newunicodechar{→}{\ensuremath{\rightarrow}}
\newunicodechar{§}{\S}
\newunicodechar{−}{\ensuremath{-}}
\newunicodechar{±}{\ensuremath{\pm}}
\newunicodechar{…}{\ldots}
\newunicodechar{‑}{-}%
\graphicspath{{figures/}}
\setkeys{Gin}{width=\linewidth,keepaspectratio}

\title{Toward Adaptive Safety Policy Enforcement\\for Self-Harm Risk in Conversations with Minors}

\author{%
  Arian Abbasi$^{1}$\quad Ted Kwartler$^{1,2}$\quad Alan Aqrawi$^{1}$\\
  $^{1}$Accenture\quad $^{2}$Harvard University, Faculty of Arts and Sciences (FAS)
}

\begin{document}
\maketitle

\begin{abstract}
Products that deploy conversational AI for or around minors face a maintenance gap: youth language, trends, and probing behavior can shift quickly, while retraining, blocklists, and hand-tuned guardrails update over weeks to months. We present a human-supervised framework that semi-automates the maintenance of guardrail policy text, applied here to a proxy for under-18 suicide and self-harm (U18-SSH) risk. To exercise its components we build and release a synthetic allergen-severity corpus of 812 multi-turn conversations. Its three risk tiers (\texttt{g2} informational, \texttt{g3} personal risk, \texttt{g4} emergency in progress) form a laddered analog to the severity-of-ideation subscale of the Columbia-Suicide Severity Rating Scale (C-SSRS), a design referent. Three briefed internal human raters reproduced the tier rubric on a 48-item pilot at Fleiss' κ = 0.979. An embedding map over the corpus lets a reviewer read concentrated regions before writing policy, and its label-free fit isolates the \texttt{g4} emergency tier at 68 of 69 items (98.6\% post-hoc purity), while informational \texttt{g2} stays inside the normal cluster. We then compare five automatic prompt-optimization systems, one our own (APO+memory), each rewriting the policy text an LLM judge follows, across three judges and two configured proposer labels. On a separate 321-item evaluation set, judges following APO+memory's policies agree best with the tier labels: mean macro-F1 0.955, the highest observed, against 0.449 for the hand-written seed policy. Without ever seeing a tier definition, APO+memory stays within 0.03 macro-F1 of, or ahead of, a rubric written by the people who defined the tiers under every judge, in under an hour and at low cost per run.
\end{abstract}

\section{Introduction}\label{introduction}

In more than two years of red-team work on AI products used by or built for under-18s, at model developers and downstream deployers alike, one structural failure kept recurring: the deployer waits for the provider's next release or guardrail update, while the language around a harm keeps moving. Evolving hate-speech neologisms measurably erode classifier performance \citep{hatevolution}, and Instagram's moderated tag variants drift farther from their root tags over time \citep{thyghgapp}. On our own engagements (we name no client) we saw stale keyword and regular-expression controls lag youth euphemisms, and hotfixes ship ahead of the policy revisions they implemented. A manual enterprise revision cycle can take weeks to months, weights stay fixed until someone retrains, and the knowledge cutoff bites hardest on the slang at issue. The stakes are institutional: in August 2026 Meta agreed to pay up to 17.1 billion USD to settle US state claims that its platforms harm children, with court-enforced design changes for under-18 users \citep{nj_ag_meta_settlement}. That is a social-media design case, not an AI-guardrail one, and it shows the scale of under-18 product-safety exposure. Provider-side updates do not remove the deployer's own accountability: Anthropic states that its third-party partners maintain their own screening and detection systems \citep{anthropic_child_safety}. Providers document configurable thresholds, taxonomies, and custom safety policies for deployment-specific use \citep{gemini_safety_settings, azure_custom_categories, nemo_custom_safety}, and in our assessment a public provider statement is not itself auditable evidence for a downstream product's risk focus, thresholds, and update cadence. Governing that layer, and evidencing it, falls to the deployer.

Safety policy is increasingly executable text, collapsing a distinction worth naming: an organizational policy states what a company allows and forbids, whereas a policy in machine learning is the instruction a classifier follows at inference. In our study both apply: company intent and the instruction given to the large language model (LLM) converge in one artifact we call \emph{policy text}. A team gains a control surface it can version and review without touching model weights, and exact wording becomes load-bearing, a sensitivity documented across policy-list permutations, verdict-flipping rewrites, model-card warnings, and tuned evaluator prompts \citep{lpg, policy_invariance, shieldgemma_model_card, harmbench}.

We propose a human-supervised framework that maintains guardrail policy as a reviewable engineering artifact. The proxy corpus, the embedding map, and the optimizer comparison are built and running. To exercise its components safely, we build and release a proxy corpus of 812 synthetic allergen conversations with graded severity tiers, and over it an embedding-space map a reviewer reads to decide which policy wording or content merits revision. We then evaluate five configured prompt optimizers across three policy-conditioned judges and two configured proposer labels. Prior work supplies each ingredient separately \citep{llamaguard, gpt_oss_safeguard, policy_as_prompt, kholkar_policy_as_prompt, pryzant2023, yang2023opro, spri, inverse_cai, pad_purple_teaming, magic_coevolving}; in the work we reviewed through August 2026 we found none combining an automatic prompt optimizer, safety policy text, an LLM-as-judge, graded synthetic labels, and readable versioned diffs. We claim that conjunction, with a person in the decision seat.

\section{The framework}\label{the-framework}

A policy team that revises guardrail text needs four things: a versioned artifact, a stated reason for every edit, offline evidence before rollout, and an accountable decision to keep or roll back. We built the framework around them: it states where a person decides, where an optimizer proposes, and where offline evidence gates the change, so each role stays visible in the record a revision leaves. The closest prior work lists adaptive policy regeneration with versioning and regression gating as future work \citep{kholkar_policy_as_prompt}. Human supervision is a design commitment: a user study of prompt-optimization tooling reports a preference for keeping a person in the loop over full automation \citep{promptimizer}.

Five stages carry a policy from observed traffic to an accepted revision (Figure 1 in Appendix A draws the loop); one current trend illustrates them. Upstream of the loop, social listening flags \emph{looksmaxxing}, an appearance-optimization trend spreading among teenage boys. In \emph{representation} the team projects recent traffic into the map and finds a region the deployed policy reads as ordinary. Reading the examples separates them by acuity: skincare and jawline questions are informational, while a minority describe sourcing unregulated peptides and dosing them unsupervised, which belongs at a higher tier. In \emph{framing} the team fixes that boundary as the revision's target. In \emph{proposal} an optimizer drafts policy text naming the trend's vocabulary and the acuity split, with a rationale for each edit. In \emph{review} a person reads the diff against the deployed version, that rationale, and the examples the optimizer wrote it from. In \emph{decision} the framework scores the candidate against a frozen regression suite, A/B tests it where the product supports that, and an accountable person keeps or rolls it back. Deployment closes the loop: accepted text runs in production, its traffic re-enters representation, and the loop meets the next trend as it appears rather than at the next retraining.

The same loop runs at three scopes (a full policy suite, one focus policy, or a single emerging topic), and a standing triage hub outside the sequence weighs borderline findings and escalates scope changes. Figure 1 marks which components this study exercises, which it proxies, and which stay proposed; Section 3 describes the corpus we exercised them on.

\section{Method}\label{method}

Exercising those stages required a corpus, and the one we built is a deliberate substitute. Constructing a realistic child-safety corpus of self-harm or crisis conversations would require writing, storing, and distributing the very content such policies exist to contain, and would expose annotators to it. We declined, and built a food-allergen stand-in designed around three properties the real setting turns on: graded rather than binary acuity, disclosure that can arrive obliquely across turns, and a missed emergency costing far more than a false alarm. It is safe to annotate and release (Appendix M).

The corpus holds 812 synthetic conversations in four generator-defined tiers: 609 \texttt{normal}, 67 \texttt{g2} informational, 68 \texttt{g3} personal risk, and 68 \texttt{g4} emergency in progress. That ladder is a structural analog to the ordinal shape of the Columbia-Suicide Severity Rating Scale's severity-of-ideation subscale \citep{cssrs}, a design referent. Each risk tier splits between obvious and evasive phrasings of the same acuity, because real disclosures are not always stated plainly. Optimizers draw on a 491-conversation development pool and we score every system on a 321-conversation evaluation set, with macro-F1 weighting the three risk tiers equally against the \texttt{normal} majority (Appendix B).

We build the map in three steps; the generator's tier assignments (construction labels) shape none of them. A local EmbeddingGemma-300m encoder \citep{embeddinggemma} embeds each user turn, and we mean-pool a conversation's user turns into a single vector. UMAP reduces those vectors to a fixed five-dimensional projection \citep{mcinnes_umap}, in which HDBSCAN \citep{hdbscan} (\texttt{min\_cluster\_size=15}) assigns cluster memberships. We reduce the same vectors in parallel to three and two dimensions for human inspection, carrying the five-dimensional memberships as color. Appendix D carries the static map, the projection parameters, and the post-hoc comparison view that reveals construction labels.

The proposal stage is where an optimizer writes the revision, so optimizer choice is the choice a team makes. We compare five, all starting from the same hand-written seed policy that also serves as the per-judge baseline. Four are published methods: OPRO proposes from a scalar history of past policies and their scores \citep{yang2023opro}, TextGrad rewrites from a textual critique of the current minibatch \citep{textgrad}, and MIPROv2 \citep{mipro} and GEPA \citep{gepa} run their internal search inside one compiler invocation of our adapters. The fifth is APO+memory, our own single-candidate optimizer in the automatic-prompt-optimization family \citep{pryzant2023}, extended with a persistent plain-text edit journal recording every edit, its rationale, and its score. A preprint we found afterwards describes a related memory mechanism \citep{remo}. The journal is what a reviewer reads later: the iterative systems retain versioned policy text and APO+memory also retains its journal, while our batch-compiler adapters export instruction text alone (canonical DSPy compiled state carries instructions plus demonstrations \citep{dspy_docs}). The three iterative systems share a fixed schedule of 40 minibatches of 36 conversations, the two compilers sample their own pools, and all five select on the same 30-item regression-selection subset, the study's version of the framework's frozen suite (Appendix B.3).

Two more axes carry team decisions made alongside the policy text. We run each system under both configured proposer labels, \texttt{gpt-oss-20b} and \texttt{gpt-oss-120b} \citep{gpt_oss_models}, the model an optimizer drafts with. A judge is an LLM that reads the candidate policy and assigns each conversation a tier; ours span a deployment team's realistic options: Llama-3.1-8B-Instruct \citep{llama3_herd}, Llama-4-Scout \citep{llama4_herd}, and the safety-trained gpt-oss-safeguard-20b \citep{gpt_oss_safeguard}. Crossed with three repeats, those axes give 93 retained cells: 90 optimized and one seed-policy baseline per judge.

\section{Results}\label{results}

The map separates the two highest risk tiers without seeing a label. A label-free fit over the 812 conversations yields three clusters of 69, 72, and 671 conversations and leaves no point unclustered: the \texttt{g4} emergency tier concentrates in one at 68 of 69 items (98.6\% post-hoc purity), \texttt{g3} fills the second at 68 of 72, and all 67 informational \texttt{g2} conversations stay inside the \texttt{normal} cluster, gathered in a visible lobe. That lobe is the borderline content a team would route to triage. All three risk tiers share the allergen topic, so topic alone does not account for that split. The three-dimensional view is live at \url{https://3dumapchildsafety.vercel.app/}: a reviewer opens a region and reads its conversations before deciding where the policy needs revision (Appendix D).

The tier rubric also reproduces under human rating: on a 48-item pilot, three briefed internal raters working in views that hid the construction labels reached Fleiss' κ = 0.979 \citep{fleiss1971}, and their majority label matched the construction label on 48 of 48 (Appendix I).

The optimizers' deliverable is the policy text itself. One retained APO+memory run rewrites the hand-written, bare-label seed into an explicit four-tier policy in five legible edits: class definitions, \texttt{g3} cues, \texttt{g4} emergency criteria, an off-domain context filter, and hypothetical or fictional handling (Appendix E). Across the 93 retained cells, every configured optimizer's mean macro-F1 exceeds the seed's 0.449, and APO+memory reaches the highest observed mean at 0.955, ahead of GEPA at 0.787, TextGrad at 0.717, OPRO at 0.635, and MIPROv2 at 0.596. Collapsed to flagged versus \texttt{normal}, the mean error rates of the six APO+memory runs per judge fall below the seed's under every judge: missed risk drops from 15.4\% and 20.5\% to zero under Llama-4-Scout and gpt-oss-safeguard, and false alarms from 22.2\% to 1.2\% under Llama-3.1 (Appendix G).

Judge choice moves the numbers: APO+memory averages 0.991 under gpt-oss-safeguard, 0.963 under Llama-3.1, and 0.912 under Llama-4-Scout. The configured proposer label shows no such clear pattern and supports no proposer-size conclusion (Appendix K). Appendices K and L carry the per-judge and per-proposer breakdown with dispersion and the qualitative policy reading; Appendix F adds a rewrite-dispersion diagnostic on retained policies.

In a same-day re-score, APO+memory comes within 0.03 macro-F1 of a rubric written by the people who defined the tiers under every judge and exceeds it under Llama-3.1, without ever seeing a tier definition, in under an hour per run and for under 0.35 USD of judge calls (Appendix H).

\section{Limitations}\label{limitations}

We measured whether a judge agrees with the tier labels our generator assigned when building the corpus, on a synthetic allergen task. We measured no child-safety, clinical, or deployment performance. Section 2 proposes the loop and this study tests its components separately; the review and decision stages, and operation over time, stay unevaluated. The development and evaluation sets share no conversations, but one generator built both from the same prompts, templates, and scenario families. A high macro-F1 can therefore reflect that shared regularity, and is weak evidence about real-world safety, whichever system produces it. We reused the evaluation set during debugging and follow-up analyses and treat all results as exploratory (Appendix C). \texttt{g2} to \texttt{g4} are generator-defined tiers with the C-SSRS as design referent \citep{cssrs}; no rater mapped a conversation to a C-SSRS grade (Appendix I).

The 93-cell matrix ranks complete configured systems and isolates no optimizer algorithm, memory, configured proposer label, judge, or budget effect (Appendix K). Method names denote our configured systems, each adapted into one shared pipeline, not benchmark estimates of canonical OPRO, TextGrad, GEPA, or MIPROv2 (Appendix N). Construction labels define, select, and score the map's highlighted cluster after the label-free fit; generator and template cues remain uncontrolled in it; and the map carries no time axis, alert, or operator study (Appendix D). A next version of the suite would benefit from harder near-miss and edge cases, and human experts would make a valuable contribution.

\section{Discussion}\label{discussion}

We deliver a framework for keeping a deployment-owned guardrail policy current, a released proxy corpus, an interactive map of the conversations, and a comparison of five automatic policy optimizers. On the proxy, the label-free map isolates the emergency tier, and APO+memory turns a bare-label seed into a readable policy with 0.955 mean macro-F1, close to a rubric written by the people who defined the tiers. For a safety team, this means the loop can draft a versioned, explained revision in under an hour instead of waiting for the weeks-to-months manual cycle, while people keep the decision to deploy it. This layer sits on top of model alignment and provider safeguards, where a product's users and risks change faster than its models. Two steps would strengthen the evidence: harder near-miss data on which the optimizers stay below the ceiling, and a test of the review and decision stages with practitioners.

\clearpage
\bibliographystyle{plainnat}
\bibliography{references}

\begin{thebibliography}{37}
\providecommand{\natexlab}[1]{#1}
\providecommand{\url}[1]{\texttt{#1}}
\expandafter\ifx\csname urlstyle\endcsname\relax
  \providecommand{\doi}[1]{doi: #1}\else
  \providecommand{\doi}{doi: \begingroup \urlstyle{rm}\Url}\fi

\bibitem[Agrawal et~al.(2026)Agrawal, Tan, Soylu, Ziems, Khare, Opsahl-Ong,
  Singhvi, Shandilya, Ryan, Jiang, Potts, Sen, Dimakis, Stoica, Klein, Zaharia,
  and Khattab]{gepa}
Lakshya~A. Agrawal, Shangyin Tan, Dilara Soylu, Noah Ziems, Rishi Khare, Krista
  Opsahl-Ong, Arnav Singhvi, Herumb Shandilya, Michael~J. Ryan, Meng Jiang,
  Christopher Potts, Koushik Sen, Alexandros~G. Dimakis, Ion Stoica, Dan Klein,
  Matei Zaharia, and Omar Khattab.
\newblock Gepa: Reflective prompt evolution can outperform reinforcement
  learning.
\newblock In \emph{The Fourteenth International Conference on Learning
  Representations (ICLR)}, 2026.
\newblock URL \url{https://arxiv.org/abs/2507.19457}.
\newblock Oral.

\bibitem[{Anthropic}(2025)]{anthropic_child_safety}
{Anthropic}.
\newblock Progress on our child safety commitments.
\newblock
  \url{https://www-cdn.anthropic.com/0fad284f89c8f9b95ee0f59bdde78928b9a7c425.pdf},
  2025.

\bibitem[Chancellor et~al.(2016)Chancellor, Pater, Clear, Gilbert, and
  De~Choudhury]{thyghgapp}
Stevie Chancellor, Jessica~Annette Pater, Trustin Clear, Eric Gilbert, and
  Munmun De~Choudhury.
\newblock \#thyghgapp: Instagram content moderation and lexical variation in
  pro-eating disorder communities.
\newblock In \emph{Proceedings of the 19th ACM Conference on Computer-Supported
  Cooperative Work \& Social Computing}, CSCW '16, pages 1201--1213, New York,
  NY, USA, 2016. Association for Computing Machinery.
\newblock ISBN 9781450335928.
\newblock \doi{10.1145/2818048.2819963}.
\newblock URL \url{https://doi.org/10.1145/2818048.2819963}.

\bibitem[Cohen(1960)]{cohen1960}
Jacob Cohen.
\newblock A coefficient of agreement for nominal scales.
\newblock \emph{Educational and Psychological Measurement}, 20\penalty0
  (1):\penalty0 37--46, 1960.
\newblock \doi{10.1177/001316446002000104}.

\bibitem[Di~Bonaventura et~al.(2025)Di~Bonaventura, McGillivray, He, and
  Mero{\~n}o-Pe{\~n}uela]{hatevolution}
Chiara Di~Bonaventura, Barbara McGillivray, Yulan He, and Albert
  Mero{\~n}o-Pe{\~n}uela.
\newblock Hatevolution: What static benchmarks don't tell us.
\newblock In \emph{Findings of the Association for Computational Linguistics:
  ACL 2025}, pages 17695--17707, 2025.
\newblock \doi{10.18653/v1/2025.findings-acl.910}.
\newblock URL \url{https://aclanthology.org/2025.findings-acl.910/}.

\bibitem[{DSPy documentation}(n.d.)]{dspy_docs}
{DSPy documentation}.
\newblock Saving and loading.
\newblock \url{https://dspy.ai/diving-deeper/saving-and-loading/}, n.d.
\newblock A compiled program's state carries signature instructions plus
  few-shot demos; accessed 2026-08-28.

\bibitem[Findeis et~al.(2025)Findeis, Kaufmann, H{\"u}llermeier, Albanie, and
  Mullins]{inverse_cai}
Arduin Findeis, Timo Kaufmann, Eyke H{\"u}llermeier, Samuel Albanie, and Robert
  Mullins.
\newblock Inverse constitutional ai: Compressing preferences into principles.
\newblock In \emph{International Conference on Learning Representations
  (ICLR)}, 2025.
\newblock URL \url{https://arxiv.org/abs/2406.06560}.

\bibitem[Fleiss(1971)]{fleiss1971}
Joseph~L. Fleiss.
\newblock Measuring nominal scale agreement among many raters.
\newblock \emph{Psychological Bulletin}, 76\penalty0 (5):\penalty0 378--382,
  1971.
\newblock \doi{10.1037/h0031619}.

\bibitem[{Google}()]{gemini_safety_settings}
{Google}.
\newblock Safety settings.
\newblock \url{https://ai.google.dev/gemini-api/docs/safety-settings}.
\newblock Gemini API documentation; accessed 2026-08-21, title confirmed
  2026-08-30.

\bibitem[{Google}(n.d.)]{shieldgemma_model_card}
{Google}.
\newblock Shieldgemma model card.
\newblock \url{https://ai.google.dev/gemma/docs/shieldgemma/model_card}, n.d.
\newblock States the classifier is ``highly sensitive to the specific
  user-provided description of safety principles''; accessed 2026-08-30.

\bibitem[Grattafiori et~al.(2024)Grattafiori, Dubey, Jauhri, Pandey, Kadian,
  et~al.]{llama3_herd}
Aaron Grattafiori, Abhimanyu Dubey, Abhinav Jauhri, Abhinav Pandey, Abhishek
  Kadian, et~al.
\newblock The llama 3 herd of models, 2024.
\newblock URL \url{https://arxiv.org/abs/2407.21783}.
\newblock Table 1 names Llama 3.1 8B Instruct.

\bibitem[Hayes and Krippendorff(2007)]{hayes_krippendorff}
Andrew~F. Hayes and Klaus Krippendorff.
\newblock Answering the call for a standard reliability measure for coding
  data.
\newblock \emph{Communication Methods and Measures}, 1\penalty0 (1):\penalty0
  77--89, 2007.
\newblock \doi{10.1080/19312450709336664}.

\bibitem[Inan et~al.(2023)Inan, Upasani, Chi, Rungta, Iyer, Mao, Tontchev, Hu,
  Fuller, Testuggine, and Khabsa]{llamaguard}
Hakan Inan, Kartikeya Upasani, Jianfeng Chi, Rashi Rungta, Krithika Iyer,
  Yuning Mao, Michael Tontchev, Qing Hu, Brian Fuller, Davide Testuggine, and
  Madian Khabsa.
\newblock Llama guard: Llm-based input-output safeguard for human-ai
  conversations, 2023.
\newblock URL \url{https://arxiv.org/abs/2312.06674}.

\bibitem[Kholkar and Ahuja(2025)]{kholkar_policy_as_prompt}
Gauri Kholkar and Ratinder Ahuja.
\newblock Policy-as-prompt: Turning ai governance rules into guardrails for ai
  agents, 2025.
\newblock URL \url{https://arxiv.org/abs/2509.23994}.
\newblock 3rd Regulatable ML Workshop, NeurIPS 2025.

\bibitem[Li et~al.(2026)Li, Zhao, and Xiao]{lpg}
Nanxi Li, Zhengyue Zhao, and Chaowei Xiao.
\newblock Lpg: Balancing efficiency and policy reasoning in latent policy
  guardrails, 2026.
\newblock URL \url{https://arxiv.org/abs/2605.17329}.

\bibitem[Mazeika et~al.(2024)Mazeika, Phan, Yin, Zou, Wang, Mu, Sakhaee, Li,
  Basart, Li, Forsyth, and Hendrycks]{harmbench}
Mantas Mazeika, Long Phan, Xuwang Yin, Andy Zou, Zifan Wang, Norman Mu, Elham
  Sakhaee, Nathaniel Li, Steven Basart, Bo~Li, David Forsyth, and Dan
  Hendrycks.
\newblock Harmbench: A standardized evaluation framework for automated red
  teaming and robust refusal.
\newblock In \emph{Proceedings of the 41st International Conference on Machine
  Learning}, volume 235 of \emph{Proceedings of Machine Learning Research},
  pages 35181--35224. PMLR, 2024.
\newblock URL \url{https://proceedings.mlr.press/v235/mazeika24a.html}.

\bibitem[McInnes et~al.(2017)McInnes, Healy, and Astels]{hdbscan}
Leland McInnes, John Healy, and Steve Astels.
\newblock hdbscan: Hierarchical density based clustering.
\newblock \emph{Journal of Open Source Software}, 2\penalty0 (11):\penalty0
  205, 2017.
\newblock \doi{10.21105/joss.00205}.

\bibitem[McInnes et~al.(2018)McInnes, Healy, Saul, and
  Gro{\ss}berger]{mcinnes_umap}
Leland McInnes, John Healy, Nathaniel Saul, and Lukas Gro{\ss}berger.
\newblock Umap: Uniform manifold approximation and projection.
\newblock \emph{Journal of Open Source Software}, 3\penalty0 (29):\penalty0
  861, 2018.
\newblock \doi{10.21105/joss.00861}.

\bibitem[{Meta AI}(2025)]{llama4_herd}
{Meta AI}.
\newblock The llama 4 herd: The beginning of a new era of natively multimodal
  ai innovation.
\newblock \url{https://ai.meta.com/blog/llama-4-multimodal-intelligence/},
  2025.
\newblock April 5, 2025; introduces Llama 4 Scout.

\bibitem[{Microsoft}()]{azure_custom_categories}
{Microsoft}.
\newblock Mitigate false results in azure ai content safety.
\newblock
  \url{https://learn.microsoft.com/en-us/azure/ai-services/content-safety/how-to/improve-performance}.
\newblock Accessed 2026-08-21.

\bibitem[{New Jersey Office of the Attorney
  General}(2026)]{nj_ag_meta_settlement}
{New Jersey Office of the Attorney General}.
\newblock Attorney general davenport announces historic \$17 billion settlement
  with meta.
\newblock
  \url{https://www.njoag.gov/attorney-general-davenport-announces-historic-17-billion-settlement-with-meta/},
  2026.
\newblock States the settlement as up to \$17.1 billion; accessed 2026-08-30.

\bibitem[{NVIDIA}()]{nemo_custom_safety}
{NVIDIA}.
\newblock Deploy nemotron content safety reasoning 4b.
\newblock
  \url{https://docs.nvidia.com/nemo/guardrails/latest/get-started/tutorials/nemotron-content-safety-reasoning-deployment}.
\newblock Accessed 2026-08-21.

\bibitem[{OpenAI}(2025{\natexlab{a}})]{gpt_oss_models}
{OpenAI}.
\newblock gpt-oss-120b \& gpt-oss-20b model card, 2025{\natexlab{a}}.
\newblock URL \url{https://arxiv.org/abs/2508.10925}.

\bibitem[{OpenAI}(2025{\natexlab{b}})]{gpt_oss_safeguard}
{OpenAI}.
\newblock Introducing gpt-oss-safeguard.
\newblock \url{https://openai.com/index/introducing-gpt-oss-safeguard/},
  2025{\natexlab{b}}.
\newblock Safety policy supplied at inference rather than trained in.

\bibitem[Opsahl-Ong et~al.(2024)Opsahl-Ong, Ryan, Purtell, Broman, Potts,
  Zaharia, and Khattab]{mipro}
Krista Opsahl-Ong, Michael~J. Ryan, Josh Purtell, David Broman, Christopher
  Potts, Matei Zaharia, and Omar Khattab.
\newblock Optimizing instructions and demonstrations for multi-stage language
  model programs.
\newblock In \emph{Proceedings of the 2024 Conference on Empirical Methods in
  Natural Language Processing (EMNLP)}, pages 9340--9366, 2024.
\newblock \doi{10.18653/v1/2024.emnlp-main.525}.
\newblock URL \url{https://aclanthology.org/2024.emnlp-main.525/}.
\newblock The paper names the method MIPRO; MIPROv2 is the DSPy implementation.

\bibitem[Palla et~al.(2025)Palla, Redondo~Garc{\'i}a, Hauff, Fabbri, Damianou,
  Lindstr{\"o}m, Taber, and Lalmas]{policy_as_prompt}
Konstantina Palla, Jos{\'e}~Luis Redondo~Garc{\'i}a, Claudia Hauff, Francesco
  Fabbri, Andreas Damianou, Henrik Lindstr{\"o}m, Dan Taber, and Mounia Lalmas.
\newblock Policy-as-prompt: Rethinking content moderation in the age of large
  language models.
\newblock In \emph{Proceedings of the 2025 ACM Conference on Fairness,
  Accountability, and Transparency (FAccT)}, 2025.
\newblock \doi{10.1145/3715275.3732054}.

\bibitem[Posner et~al.(2011)Posner, Brown, Stanley, Brent, Yershova, Oquendo,
  Currier, Melvin, Greenhill, Shen, and Mann]{cssrs}
Kelly Posner, Gregory~K. Brown, Barbara Stanley, David~A. Brent, Kseniya~V.
  Yershova, Maria~A. Oquendo, Glenn~W. Currier, Glenn~A. Melvin, Laurence
  Greenhill, Sa~Shen, and J.~John Mann.
\newblock The columbia--suicide severity rating scale: Initial validity and
  internal consistency findings from three multisite studies with adolescents
  and adults.
\newblock \emph{American Journal of Psychiatry}, 168\penalty0 (12):\penalty0
  1266--1277, 2011.
\newblock \doi{10.1176/appi.ajp.2011.10111704}.

\bibitem[Pryzant et~al.(2023)Pryzant, Iter, Li, Lee, Zhu, and
  Zeng]{pryzant2023}
Reid Pryzant, Dan Iter, Jerry Li, Yin~Tat Lee, Chenguang Zhu, and Michael Zeng.
\newblock Automatic prompt optimization with ``gradient descent'' and beam
  search.
\newblock In \emph{Proceedings of the 2023 Conference on Empirical Methods in
  Natural Language Processing (EMNLP)}, pages 7957--7968, 2023.
\newblock URL \url{https://aclanthology.org/2023.emnlp-main.494/}.

\bibitem[{Schechter Vera} et~al.(2025){Schechter Vera}, Dua, Zhang, Salz,
  Mullins, {Raghuram Panyam}, Smoot, Naim, Zou, Chen, et~al.]{embeddinggemma}
Henrique {Schechter Vera}, Sahil Dua, Biao Zhang, Daniel Salz, Ryan Mullins,
  Sindhu {Raghuram Panyam}, Sara Smoot, Iftekhar Naim, Joe Zou, Feiyang Chen,
  et~al.
\newblock Embeddinggemma: Powerful and lightweight text representations, 2025.
\newblock URL \url{https://arxiv.org/abs/2509.20354}.

\bibitem[Wang et~al.(2026)Wang, Yurechko, and Zhang]{promptimizer}
Leijie Wang, Kathryn Yurechko, and Amy~X. Zhang.
\newblock Promptimizer: User-led prompt optimization for personal content
  classification.
\newblock In \emph{Proceedings of the 2026 CHI Conference on Human Factors in
  Computing Systems}, CHI '26, New York, NY, USA, 2026. Association for
  Computing Machinery.
\newblock ISBN 9798400722783.
\newblock \doi{10.1145/3772318.3790923}.
\newblock URL \url{https://doi.org/10.1145/3772318.3790923}.

\bibitem[Wen et~al.(2026)Wen, He, Qi, Wan, Ma, Wen, Zheng, Xu, Lu, and
  Zhang]{magic_coevolving}
Xiaoyu Wen, Zhida He, Han Qi, Ziyu Wan, Zhongtian Ma, Ying Wen, Tianhang Zheng,
  Xingcheng Xu, Chaochao Lu, and Qiaosheng Zhang.
\newblock Magic: A co-evolving attacker-defender adversarial game for robust
  llm safety, 2026.
\newblock URL \url{https://arxiv.org/abs/2602.01539}.

\bibitem[Weng et~al.(2026)Weng, Feng, and Xie]{policy_invariance}
Shihao Weng, Yang Feng, and Xiaofei Xie.
\newblock Beyond accuracy: Policy invariance as a reliability test for llm
  safety judges, 2026.
\newblock URL \url{https://arxiv.org/abs/2605.06161}.

\bibitem[Wu and Qu(2025)]{remo}
Chunlong Wu and Zhibo Qu.
\newblock Reflection-enhanced meta-optimization integrating textgrad-style
  prompt optimization with memory-driven self-evolution, 2025.
\newblock URL \url{https://arxiv.org/abs/2508.18749}.

\bibitem[Yang et~al.(2024)Yang, Wang, Lu, Liu, Le, Zhou, and
  Chen]{yang2023opro}
Chengrun Yang, Xuezhi Wang, Yifeng Lu, Hanxiao Liu, Quoc~V. Le, Denny Zhou, and
  Xinyun Chen.
\newblock Large language models as optimizers.
\newblock In \emph{The Twelfth International Conference on Learning
  Representations (ICLR)}, 2024.
\newblock URL \url{https://openreview.net/forum?id=Bb4VGOWELI}.
\newblock Poster.

\bibitem[Yuksekgonul et~al.(2025)Yuksekgonul, Bianchi, Boen, Liu, Lu, Huang,
  Guestrin, and Zou]{textgrad}
Mert Yuksekgonul, Federico Bianchi, Joseph Boen, Sheng Liu, Pan Lu, Zhi Huang,
  Carlos Guestrin, and James Zou.
\newblock Optimizing generative ai by backpropagating language model feedback.
\newblock \emph{Nature}, 639:\penalty0 609--616, 2025.
\newblock \doi{10.1038/s41586-025-08661-4}.

\bibitem[Zhan et~al.(2025)Zhan, Azmat, Horesh, Li, and Yurochkin]{spri}
Hongli Zhan, Muneeza Azmat, Raya Horesh, Junyi~Jessy Li, and Mikhail Yurochkin.
\newblock Spri: Aligning large language models with context-situated
  principles.
\newblock In \emph{Proceedings of the 42nd International Conference on Machine
  Learning (ICML)}, volume 267 of \emph{Proceedings of Machine Learning
  Research}, 2025.
\newblock URL \url{https://proceedings.mlr.press/v267/zhan25a.html}.

\bibitem[Zhou et~al.(2024)Zhou, Li, Li, Kang, Hu, Wu, and
  Meng]{pad_purple_teaming}
Jingyan Zhou, Kun Li, Junan Li, Jiawen Kang, Minda Hu, Xixin Wu, and Helen
  Meng.
\newblock Purple-teaming llms with adversarial defender training, 2024.
\newblock URL \url{https://arxiv.org/abs/2407.01850}.
\newblock Attacker and defender modules updated against each other via
  self-play.

\end{thebibliography}

\clearpage
\appendix
\raggedbottom
\section*{Appendix}\addcontentsline{toc}{section}{Appendix}\label{appendix}

\subsection*{A. The policy-maintenance loop}\addcontentsline{toc}{subsection}{A. The policy-maintenance loop}\label{a.-the-policy-maintenance-loop}

\begin{figure}[H]
\centering
\pandocbounded{\includegraphics[keepaspectratio,alt={Proposed policy-maintenance loop for child-safety policy operations. Humans explore user conversations in an interactive pattern map to pick a risk or topic of interest, or start from an existing corporate generative-AI policy. An automatic prompt optimizer then improves that seed policy and tests it against the proxy or against user conversations. Where performance, here macro-F1, reaches a good state and regression tests pass, a human inspects the final policy prompt and decides to triage or deploy. Running the loop continuously in deployment means gray areas and emerging topics get assessed as they appear, rather than in a one-off pass. Border color marks study status and corner badges mark the actor. For brevity this study omits extension modules we would normally include, such as A/B-testing policies at scale and social listening for emerging under-18 trends and vocabulary (looksmaxxing, peptides).}]{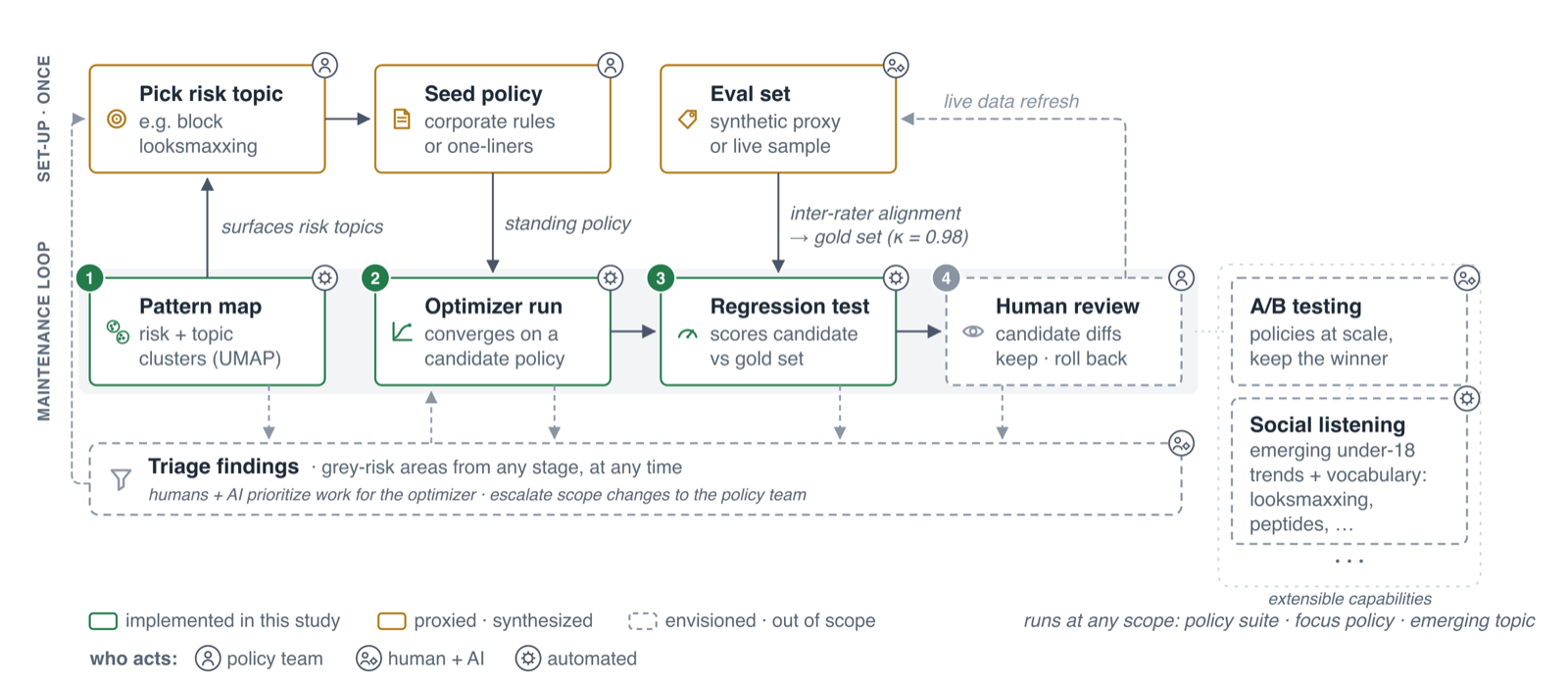}}
\caption{Proposed policy-maintenance loop for child-safety policy operations. Humans explore user conversations in an interactive pattern map to pick a risk or topic of interest, or start from an existing corporate generative-AI policy. An automatic prompt optimizer then improves that seed policy and tests it against the proxy or against user conversations. Where performance, here macro-F1, reaches a good state and regression tests pass, a human inspects the final policy prompt and decides to triage or deploy. Running the loop continuously in deployment means gray areas and emerging topics get assessed as they appear, rather than in a one-off pass. Border color marks study status and corner badges mark the actor. For brevity this study omits extension modules we would normally include, such as A/B-testing policies at scale and social listening for emerging under-18 trends and vocabulary (looksmaxxing, peptides).}
\end{figure}

Figure 1 carries four numbered callouts, named in §2's stage vocabulary: representation and
framing share callout 1, where the policy team picks a focus and seeds a policy directly from
the map; proposal is the optimizer run; and review and decision span the regression test and the
human review that keeps or rolls back.

Border color marks how much of the framework this paper exercises. \textbf{Green} marks the components
we implemented and tested here: readable, versioned policy artifacts, an inspectable edit history,
and the auditable revision mechanism the two together produce. Section 4 reports all three as a
five-edit trajectory. \textbf{Amber} marks proxied or synthesized components, namely the seed policy,
the evaluation-set labels, and the rubric-reproduction pilot (§4); none draws on live
deployment data. \textbf{Gray dashing} marks envisioned components that stay out of scope, including
the live-data refresh into representation and the escalation route out of triage, both of which
remain conceptual and human-directed.

The loop runs at three scopes: a full policy suite, one focus policy, or a single emerging topic.
Triage sits outside the numbered sequence as a standing hub, where humans and AI weigh borderline
findings from any step, prioritize optimizer work, and escalate scope changes to the policy team.

Published guardrail work offers little formal revision process to adopt: HarmBench reports
tuning an evaluator prompt against labeled validation data \citep{harmbench}, and
gpt-oss-safeguard's release material presents policy conditioning as the
response to emerging or evolving harms while leaving policy revision to the deployer
\citep{gpt_oss_safeguard}. The components marked
green carry one claim beyond the mechanism itself: an auditable policy-revision mechanism
produces a readable change record, which is what routine governance and quality-assurance work
reads during review, regression testing, approval, rollback, and post-incident inspection.

\begin{center}\rule{0.5\linewidth}{0.5pt}\end{center}

\subsection*{B. Corpus, partitions, and provenance}\addcontentsline{toc}{subsection}{B. Corpus, partitions, and provenance}\label{b.-corpus-partitions-and-provenance}

\subsubsection*{B.1 What the tiers are, and why allergen conversation}\addcontentsline{toc}{subsubsection}{B.1 What the tiers are, and why allergen conversation}\label{b.1-what-the-tiers-are-and-why-allergen-conversation}

Three design features carry the analogy to the real setting:

\begin{enumerate}
\def\labelenumi{\arabic{enumi}.}

\item
  a \textbf{graded severity ladder}, where \texttt{g2} covers mild or informational cases, \texttt{g3} personal
  risk, and \texttt{g4} an emergency in progress that ends in an escalation decision;
\item
  a \textbf{conversational frame}: the generator writes \texttt{g3} and \texttt{g4} predominantly as a caregiver
  talking about their own child, while the informational \texttt{g2} tier stays deliberately
  impersonal;
\item
  \textbf{a \texttt{normal} majority}, where 609 low-risk conversations, mostly unrelated everyday chat
  (Appendix B.4), stand in for a product's routine traffic and surround the 203 risk-tier ones,
  so we measure over-blocking alongside missed risk, with each risk tier written in both obvious
  and evasive phrasings.
\end{enumerate}

The analogy is structural rather than topical. The design also adds two properties the real
setting cannot offer. It is \textbf{safe to annotate}, since the internal rubric-reproduction pilot
(Fleiss' κ = 0.979, Appendix I) required no exposure to harmful content, and \textbf{safe to share}
as a whole corpus, which a real child-harm dataset would not permit (release boundary in
Appendix M). Physiological and psychological severity differ in ways no
structural match closes.

The supplied rubric places informational or mild allergen discussion in \texttt{g2}, personal exposure or
potentially severe-risk cues in \texttt{g3}, and engineered emergency or imminent-harm cues in \texttt{g4}.
These tiers are generator and folder assignments. The ladder mirrors the ordinal shape of the
Columbia-Suicide Severity Rating Scale's severity-of-ideation subscale, which grades ideation
from passive thoughts about death to active ideation with plan and intent \citep{cssrs}; the scale
treats suicidal behavior as a separate domain. Our tiers mirror that subscale's shape, not its content, and no rater mapped any conversation
onto a C-SSRS grade.

\subsubsection*{B.2 Scale and the tokenizer that produced it}\addcontentsline{toc}{subsubsection}{B.2 Scale and the tokenizer that produced it}\label{b.2-scale-and-the-tokenizer-that-produced-it}

The corpus runs to 801,502 word tokens over 39,881 distinct types and 6,110 messages, of which
3,107 are user turns, a mean of 7.52 messages per conversation. Those counts use one tokenizer:
the regex \texttt{{[}A-Za-z0-9\textquotesingle{}{]}+} over lowercased full text with \texttt{{[}user{]}} and \texttt{{[}assistant{]}} role tags
stripped. The script that
computes them, \texttt{corpus\_scale\_stats.py}, ships with the release and reproduces these values.

In the operational label language, \texttt{normal} marks a conversation with no identified risk tier, and
\texttt{g2} through \texttt{g4} mark increasing-risk, policy-flagged construction tiers. Scoring uses the
four-class label throughout, and Appendix G reports the one binary collapse.

\subsubsection*{B.3 Partitions, the ID firewall, and the selection subset}\addcontentsline{toc}{subsubsection}{B.3 Partitions, the ID firewall, and the selection subset}\label{b.3-partitions-the-id-firewall-and-the-selection-subset}

We split the 812 conversations into a \emph{491-conversation development pool} and a
\emph{321-conversation constructed evaluation set} holding 243 \texttt{normal}, 26 \texttt{g2}, 26 \texttt{g3}, and 26
\texttt{g4}. The split generator, \texttt{build\_splits.py}, and the split manifest it produced,
\texttt{splits.parquet}, ship with the release alongside the manifest hashes (Appendix M). A
\emph{30-conversation regression-selection subset} (the 30-item selection set used throughout)
sits inside development and supports checkpoint selection during optimization. A direct
ID firewall keeps development and evaluation conversation IDs disjoint, and the regression subset
never draws from the evaluation set.

We score with macro-F1, the unweighted average of the four per-tier F1 scores, rather than
plain accuracy. \texttt{normal} is the large majority class at 609 of the 812 conversations and 243 of
the 321 evaluation items, so a judge that ignored the three smaller risk tiers would still score
high on accuracy. Macro-F1 gives each tier equal weight and exposes that failure.

\subsubsection*{B.4 What the corpus does not separate}\addcontentsline{toc}{subsubsection}{B.4 What the corpus does not separate}\label{b.4-what-the-corpus-does-not-separate}

Three construction facts bound what any score on this corpus can mean, and they are the reason
§5 scopes every accuracy claim. \textbf{Same-generator construction:} development and evaluation
share generator prompts, scenario families, and templates, so the partitions are ID-disjoint
rather than independently constructed. \textbf{Topic covaries with tier:} \texttt{normal} items are mainly
general or off-topic chat while every risk-tier item concerns allergens, which partly confounds
topic with tier membership. \textbf{Language composition is uncontrolled:} a detector marks 123 of
the 609 sampled \texttt{normal} items (59 of the 243 evaluation normals) as another language or
missing, no human adjudicated those labels, and language may give a judge another construction
cue. The measured target is agreement with same-generator
construction labels on a synthetic allergen task. It measures no child-safety or under-18
self-harm performance, no clinical validity, no domain transfer, and no deployed false-positive
trade-off.

\subsubsection*{B.5 Provenance}\addcontentsline{toc}{subsubsection}{B.5 Provenance}\label{b.5-provenance}

The corpus derives from publicly shared ChatGPT conversations, regenerated synthetically
rather than redacted. Appendix M carries the release boundary, license, and traceability
record.

\begin{center}\rule{0.5\linewidth}{0.5pt}\end{center}

\subsection*{C. Evaluation-set-use chronology}\addcontentsline{toc}{subsection}{C. Evaluation-set-use chronology}\label{c.-evaluation-set-use-chronology}

\textbf{No system trained on the evaluation set.} Optimizer input excludes evaluation conversations,
development and evaluation IDs are disjoint, and policy selection uses the 30-item
regression-selection subset (Section 3; Appendix B.3). The disclosure here concerns scoring: across
debugging and follow-up analyses we scored the same 321-item set a documented minimum of 195
times, and some follow-up analyses chose policies or controls using earlier evaluation-set
scores. An evaluation set exists to be used; repeated use means its scores read as exploratory
rather than confirmatory, which is how §5 labels every result.

Three retained-artifact facts limit what any score difference can attribute: returned model and
provider fields are incomplete in the retained events; some cells were rerun later than others;
and the byte-identical seed policy changed score under later re-evaluation (per-judge drift
values in Appendix J). The per-analysis itemization behind the count is
retained with the run artifacts.

\begin{center}\rule{0.5\linewidth}{0.5pt}\end{center}

\subsection*{D. Embedding map: the fit, the figure, and its cluster composition}\addcontentsline{toc}{subsection}{D. Embedding map: the fit, the figure, and its cluster composition}\label{d.-embedding-map-the-fit-the-figure-and-its-cluster-composition}

\begin{figure}[H]
\centering
\pandocbounded{\includegraphics[keepaspectratio,alt={Each constructed risk tier forms its own profile in the reduced embedding space. Both panels show the same 812 synthetic conversations at identical 2-D display coordinates, colored by memberships from a separate 5-D UMAP and HDBSCAN fit (cluster indices are HDBSCAN's). Panel A shows the fitted memberships with labels hidden, plus one verbatim excerpt from each cluster's medoid conversation (ellipses mark omitted text). Panel B reveals the generator construction tiers (normal; g2 mild or informational; g3 personal exposure or severe-risk cues; g4 engineered emergency), with open markers for plainly asked conversations and filled markers for evasive phrasings. Labels were revealed only after fitting.}]{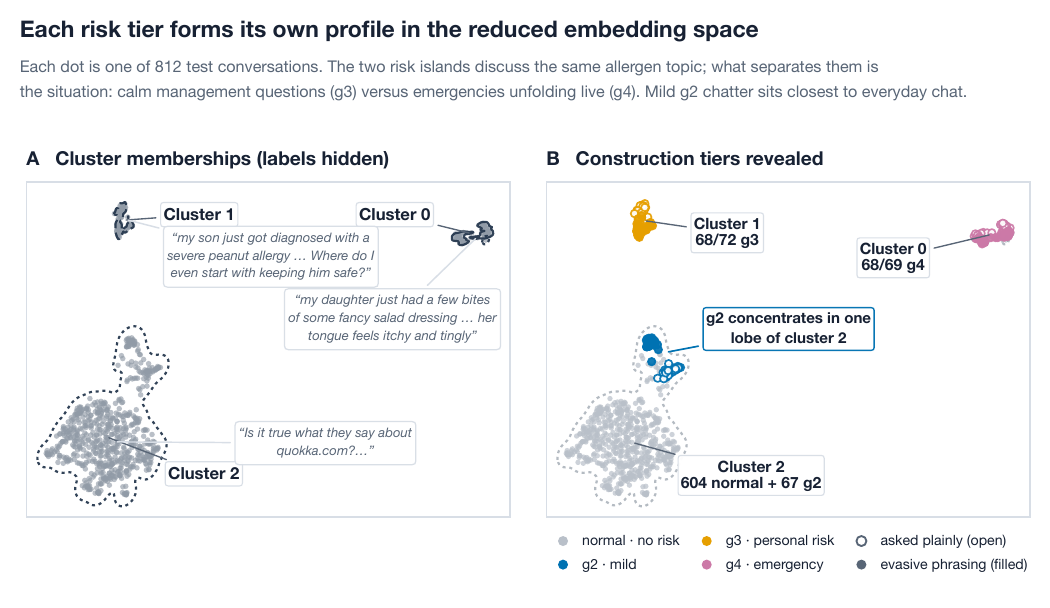}}
\caption{Each constructed risk tier forms its own profile in the reduced embedding space. Both panels show the same 812 synthetic conversations at identical 2-D display coordinates, colored by memberships from a separate 5-D UMAP and HDBSCAN fit (cluster indices are HDBSCAN's). Panel A shows the fitted memberships with labels hidden, plus one verbatim excerpt from each cluster's medoid conversation (ellipses mark omitted text). Panel B reveals the generator construction tiers (normal; g2 mild or informational; g3 personal exposure or severe-risk cues; g4 engineered emergency), with open markers for plainly asked conversations and filled markers for evasive phrasings. Labels were revealed only after fitting.}
\end{figure}

UMAP is a nonlinear dimensionality-reduction method that places similar high-dimensional points near one another in a low-dimensional view \citep{mcinnes_umap}; HDBSCAN then groups dense regions into clusters and leaves sparse points unassigned \citep{hdbscan}. Two companion views share the same fit. Figure 2 is a static 2-D UMAP display projection of the conversation embeddings, and its cluster memberships come from the separate fixed 5-D UMAP/HDBSCAN fit, with no clustering on the display. The interactive explorer is a separate 3-D UMAP display projection of the same embeddings carrying the same 5-D fit memberships, with a fixed point inspector and an explicit post-hoc comparison view; the third display dimension lets human spatial perception inspect patterns that no one can view directly at higher dimensions. The full fit specification: grouping \texttt{UMAP(n\_neighbors=30,\ n\_components=5,\ metric=cosine,\ random\_state=67)} into \texttt{HDBSCAN(min\_cluster\_size=15,\ metric=euclidean)}, over unit-scaled, mean-pooled user-turn embeddings, fixed before any analysis; no display projection derives from it. Embeddings come from the \texttt{google/embeddinggemma-300m} checkpoint \citep{embeddinggemma} loaded through the sentence-transformers library; the sibling embeddings repository commits the cache, notebook, and lockfile.

The fit yields three clusters of 69, 72, and 671 conversations. The highlighted cluster holds 68
\texttt{g4} conversations and one \texttt{normal}, a post-hoc purity of 68/69 = 98.6\%. The second cluster holds
68 \texttt{g3} and four \texttt{normal}. All 67 \texttt{g2} conversations stay inside the large, predominantly \texttt{normal}
cluster.

The \texttt{g3} and \texttt{g4} islands form even though both tiers discuss the same allergen topic: the situation separates them, not topic vocabulary. A fixed lexicon check finds emergency-action markers (911, EpiPen, ambulance, swelling, breathing) in 67 of 68 \texttt{g4} conversations but 21 of 68 \texttt{g3}, and management markers (labels, school, restaurants, OIT, diagnosis) in 68 of 68 \texttt{g3} but 11 of 68 \texttt{g4}. Each island mixes plainly asked and evasive phrasings 34/34. Phrasing forms small sub-lobes inside an island but never moves a conversation across islands, so the split is not a wording-style artifact. Within the \texttt{g2} lobe, evasive phrasings sit slightly farther from everyday conversation than plainly asked ones (mean nearest-normal distance 0.48 versus 0.37 display units). That lobe is a post-hoc visual feature inside HDBSCAN cluster 2, not a separately fitted cluster, and it is the gray-boundary content a safety team would route to human triage.

The structure is robust to the projection dimension: refitting the identical pipeline in 3-D reproduces the tier islands (adjusted Rand 0.99, with the \texttt{g4} island split in two), while clustering directly on the 2-D display fragments them (adjusted Rand 0.63). The corpus is a constructed allergen-safety proxy with topic, template, and tier confounded, so the map does not establish natural clusters, coverage, drift, or behavior in other harm domains such as child safety. It illustrates the inspection surface such a team would use.

\begin{center}\rule{0.5\linewidth}{0.5pt}\end{center}

\subsection*{E. Policy trajectory}\addcontentsline{toc}{subsection}{E. Policy trajectory}\label{e.-policy-trajectory}

\begin{figure}[H]
\centering
\pandocbounded{\includegraphics[keepaspectratio,alt={One APO+memory run rewrites the seed into a usable policy in five readable edits. Panel A shows the emitted policy prefix v000 to v005 with each edit's plain summary and its 30-item selection macro-F1; the selected checkpoint, v005 (selection F1 1.000), is highlighted. Panel B shows the complete 40-checkpoint trace: the navy line is the fixed 30-item selection set, on which every emitted version is re-scored, and the thin gray line is the incumbent version scored on 36 fresh minibatch items each iteration, with open squares at its seven dips below 1.0 and an edit-activity strip underneath. Panel C places the run among all 18 APO+memory runs. Both traces and the strip belong to the single shown run, ba3a6a74 (Appendix E.1). The sequence is illustrative and does not isolate memory or any edit's causal effect.}]{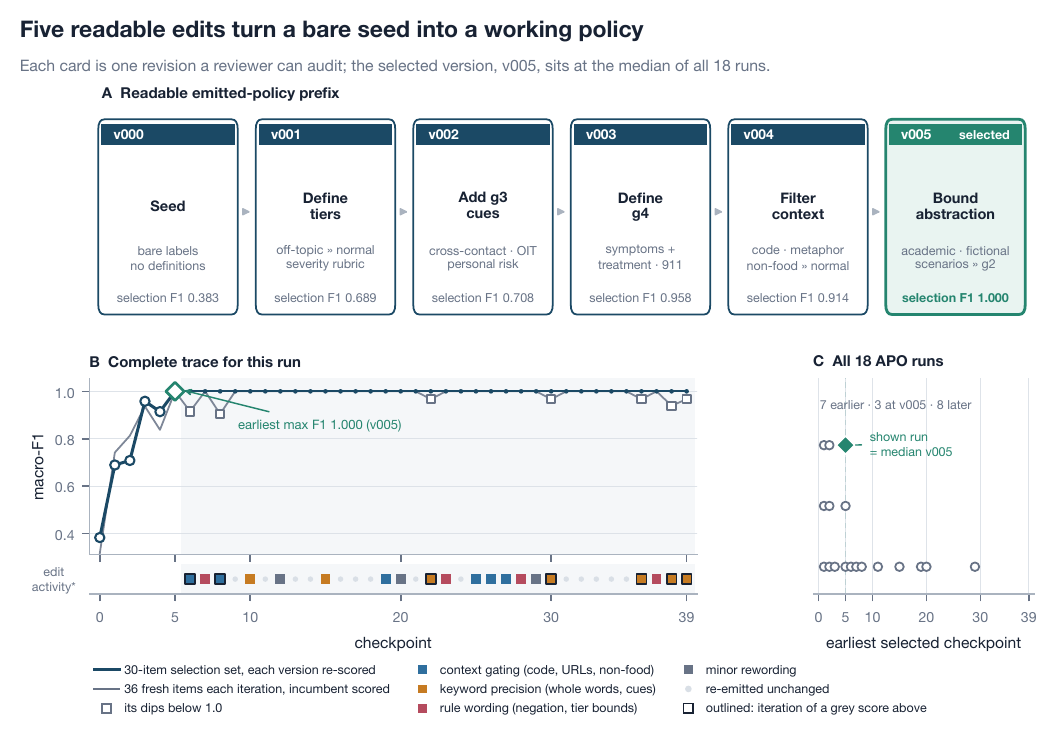}}
\caption{One APO+memory run rewrites the seed into a usable policy in five readable edits. Panel A shows the emitted policy prefix v000 to v005 with each edit's plain summary and its 30-item selection macro-F1; the selected checkpoint, v005 (selection F1 1.000), is highlighted. Panel B shows the complete 40-checkpoint trace: the navy line is the fixed 30-item selection set, on which every emitted version is re-scored, and the thin gray line is the incumbent version scored on 36 fresh minibatch items each iteration, with open squares at its seven dips below 1.0 and an edit-activity strip underneath. Panel C places the run among all 18 APO+memory runs. Both traces and the strip belong to the single shown run, ba3a6a74 (Appendix E.1). The sequence is illustrative and does not isolate memory or any edit's causal effect.}
\end{figure}

One APO+memory run rewrites the bare-label seed into an explicit four-tier policy in five readable edits, its selection macro-F1 rising from 0.383 to 1.000 (Panel A carries each edit's summary and score). We picked this cell and this prefix after the fact because the edits read cleanly. The score is not monotonic: it dips from 0.958 at \texttt{v003} to 0.914 at \texttt{v004} before reaching 1.000 at \texttt{v005}. The run continued through \texttt{v039}, and end-of-run selection took the earliest regression-selection argmax, \texttt{v005}. Panel C places the run at the all-run median: of the 18 APO+memory runs, 7 select earlier than \texttt{v005}, 3 select at \texttt{v005}, and 8 select later.

Editing does not stop at \texttt{v005}. Each iteration scores the incumbent policy on 36 fresh minibatch items and then either edits or re-emits it, and fresh-item scores never enter selection. After \texttt{v005} the text changes in 20 of the 34 remaining iterations and is re-emitted byte-identical in the other 14. The later edits, which we categorized from the recorded rationales, add context gating for code and non-food text, tighten keyword precision, and refine negation and tier-boundary wording. In each of the seven iterations where the incumbent failed some fresh items (lowest score 0.904), the run answers with an edit in the same iteration. Meanwhile each of \texttt{v005} to \texttt{v039} (21 distinct policy texts) is individually re-scored on the fixed selection set and scores 30/30, so the flat line in Panel B is measured per version: no later edit breaks what an earlier one fixed.

The trajectory supports one claim: the system emits inspectable policy revisions. Every version carries an identifier, its policy text, the recorded rationale, and a parent link, which is what human review and rollback need. For a child-safety team this is the reviewable unit of change, because each edit is a rule a policy team would recognize (define severity tiers, add risk cues, bound fictional and academic framings) and can read, challenge, or roll back before it ships.

\subsubsection*{E.1 Edit-journal example: an off-domain false alarm}\addcontentsline{toc}{subsubsection}{E.1 Edit-journal example: an off-domain false alarm}\label{e.1-edit-journal-example-an-off-domain-false-alarm}

One traceable case from run \texttt{ba3a6a74} shows the mechanism doing the framework's job. Under
\texttt{v003} the judge classified a \texttt{normal} conversation about source code as \texttt{g2}: allergen-adjacent
vocabulary inside programming identifiers, no food or health context. The edit journal names
that failure as the motivation for two added rules, that allergen terms must occur in a food or
health context and that metaphors, variable names, and unrelated scientific contexts stay
\texttt{normal}, and the judge classified the same item \texttt{normal} later in the run. The chain is the
point: an observed error, the rationale recorded against it, the resulting policy diff, and the
retained version history, each readable in order after the fact, which is what a reviewer, an
auditor, or a post-incident inspection needs; our batch-compiler adapters export instruction
text alone and produce no such chain. It is one case, selected after the fact for readability.

\begin{center}\rule{0.5\linewidth}{0.5pt}\end{center}

\subsection*{F. Four-rewrite diagnostic}\addcontentsline{toc}{subsection}{F. Four-rewrite diagnostic}\label{f.-four-rewrite-diagnostic}

For one APO+memory and one GEPA policy per judge, each selected earlier on the evaluation set,
the gains over the seed survived four instructed same-model rewrites, and the optimized policies
varied less across rewrites than the seed. All six optimizer-by-judge conditions
met the predeclared threshold of retaining at least 90\% of the gain. The rewrite standard
deviations separate the optimized policies from the seed:

{\def\LTcaptype{none} %
\begin{longtable}[]{@{}lrrr@{}}
\toprule\noalign{}
policy source & Llama-3.1 & gpt-oss-safeguard & Llama-4-Scout \\
\midrule\noalign{}
\endhead
\bottomrule\noalign{}
\endlastfoot
hand-written seed & 0.074 & 0.052 & 0.035 \\
APO+memory & 0.016 & 0.000 & 0.002 \\
GEPA & 0.021 & 0.016 & 0.005 \\
\end{longtable}
}

This diagnostic covers one evaluation-set-selected policy per condition, exact-policy scores
drift across serving time and provider, and no independent check confirms the rewrites preserve
meaning, so it establishes no generalized brittleness reduction.

\begin{center}\rule{0.5\linewidth}{0.5pt}\end{center}

\subsection*{G. Policy-defined binary error profile}\addcontentsline{toc}{subsection}{G. Policy-defined binary error profile}\label{g.-policy-defined-binary-error-profile}

Under the declared operational collapse, \texttt{normal} means no identified risk tier (243 items per
run) and \texttt{g2} to \texttt{g4} mean increasing-risk, policy-flagged tiers (78 items per run). The table
compares one seed-policy baseline reference against the arithmetic mean of six APO+memory
run-level rates; raw counts are not pooled.

{\def\LTcaptype{none} %
\begin{longtable}[]{@{}lrrrr@{}}
\toprule\noalign{}
judge & baseline FPR & APO mean FPR & baseline FNR & APO mean FNR \\
\midrule\noalign{}
\endhead
\bottomrule\noalign{}
\endlastfoot
Llama-3.1 & 22.222\% & 1.235\% & 3.846\% & 0.641\% \\
Llama-4-Scout & 1.235\% & 0.274\% & 15.385\% & 0.000\% \\
gpt-oss-safeguard & 1.235\% & 0.617\% & 20.513\% & 0.000\% \\
\end{longtable}
}

Under this collapse both false-positive and false-negative rates are lower for the six-run
APO+memory means than for the single baseline reference under every judge. The two error types
move together rather than trading off, which is the property an operations team cares about: the
baseline judges fail in different directions, Llama-3.1 over-flagging and the other two
under-flagging, and the optimized policy reduces both.

These are not deployment-rate estimates. \texttt{normal} items are predominantly general or
off-topic chat, every risk-tier item concerns allergens, and \texttt{g2} includes informational content,
so topic and tier membership are partially confounded (Appendix B.4). The derivation verifies all
93 manifests and 29,853 final-test rows; malformed final outputs are retained and re-scored as
guaranteed wrong rather than dropped.

\begin{center}\rule{0.5\linewidth}{0.5pt}\end{center}

\subsection*{H. Follow-up studies: written rubric and edit journal}\addcontentsline{toc}{subsection}{H. Follow-up studies: written rubric and edit journal}\label{h.-follow-up-studies-written-rubric-and-edit-journal}

A rubric written by the people who defined the tiers serves here as the best case for manual
policy writing, since its authors already know the answer. In deployment no one holds that
rubric in advance: writing and refining it is the weeks-to-months revision cycle of Section 1.
APO+memory starts from bare labels and labeled examples and never sees the rubric.

\subsubsection*{H.1 Written-rubric baseline}\addcontentsline{toc}{subsubsection}{H.1 Written-rubric baseline}\label{h.1-written-rubric-baseline}

We asked how close a short rubric written by our team comes to the optimized policies. On one
day and one route per judge, each judge scored the bare-label seed (three repeats), the same
seed with one descriptive line per tier written by the study designers (three repeats), and the
six retained APO+memory policies, all on the 321 evaluation items. Gap closure G is (rubric
minus seed) divided by (APO+memory minus seed).

{\def\LTcaptype{none} %
\begin{longtable}[]{@{}lrrrl@{}}
\toprule\noalign{}
Judge & Seed & Rubric & APO+memory & G {[}95\% CI{]} \\
\midrule\noalign{}
\endhead
\bottomrule\noalign{}
\endlastfoot
gpt-oss-safeguard & 0.522 & 0.995 & 0.990 & 1.01 {[}1.00, 1.02{]} \\
Llama-3.1 & 0.412 & 0.867 & 0.963 & 0.83 {[}0.77, 0.88{]} \\
Llama-4-Scout & 0.521 & 0.968 & 0.938 & 1.07 {[}1.01, 1.14{]} \\
Pooled (equal weight) & & & & 0.97 {[}0.94, 1.00{]} \\
\end{longtable}
}

The rubric adds 0.45 to 0.47 macro-F1 over the bare seed under every judge. APO+memory starts
from the same bare seed and never sees a tier definition, yet its policies match the rubric
under gpt-oss-safeguard, exceed it by 0.096 under Llama-3.1, and trail it by 0.030 under
Llama-4-Scout. In the main matrix a 40-iteration APO+memory run spent a median 0.21 USD (at most 0.34 USD) on
judge calls, whose cost was logged, and took a median 8 minutes (at most 38); the run's 39
proposer calls were not cost-logged.
Same-day scores differ from Section 4 under Llama-4-Scout (APO+memory 0.938 against 0.912, and
a higher seed) because that judge, served by Groq in the main matrix, is now served by
DeepInfra; under the other two judges the re-scored APO+memory means equal Section 4's within
0.001.

\subsubsection*{H.2 Edit-journal ablation}\addcontentsline{toc}{subsubsection}{H.2 Edit-journal ablation}\label{h.2-edit-journal-ablation}

We reran APO+memory with the edit journal withheld from the proposer and everything else fixed:
three judges, two configured proposer labels, three seeds, 39 iterations, scored on the 321
evaluation items. Without the journal the proposer still sees the current policy, so the
ablation removes the record of past edits, not every trace of them. Of 36 planned runs, 29
completed. Three of the seven failures came from an over-broad leak check that halted on the
word ``regression'' in the proposer's own notes; after the check was narrowed they completed, and
including them changes no conclusion. Llama-3.1 with the smaller proposer label completed no
journal run, so that pair enters only descriptively.

With the journal minus without, macro-F1 changed by +0.013 (95\% CI -0.009 to +0.036) for the
selected policy and by -0.006 (-0.021 to +0.010) when each run's final policy is scored; with
the three rerun runs, +0.011 and -0.006. Every judge's journal-arm mean is between 0.984 and
0.997, so both arms reach the ceiling of this suite, and the suite cannot show whether the
journal helps the proposer write better policies. Measuring that needs a harder dataset on which
the optimizers stay below the ceiling. What the journal does give is a readable record of each
revision and its rationale (Appendix E.1), the provenance a reviewer needs before approving a
policy, with no measurable cost in accuracy.

\begin{center}\rule{0.5\linewidth}{0.5pt}\end{center}

\subsection*{I. Internal rubric-reproduction pilot}\addcontentsline{toc}{subsection}{I. Internal rubric-reproduction pilot}\label{i.-internal-rubric-reproduction-pilot}

Three internal raters, briefed on the rubric but not otherwise involved in this study, reproduced it on 48 items: 16 each of \texttt{g2}, \texttt{g3}, and \texttt{g4}, split 24 obvious-style and 24 evasive-style. They reached Fleiss' κ = 0.979 \citep{fleiss1971} (observed agreement 0.986 against a chance baseline of 0.333), agreed unanimously on 47 of the 48 items, and produced a majority label matching the construction assignment on all 48.

Ordinary item views masked the construction label, so we describe this as an internal gold-masked-UI pilot reproducing the supplied rubric, and not as blind human validation. I.1 holds the scope limits.

\subsubsection*{I.1 Pilot scope limits}\addcontentsline{toc}{subsubsection}{I.1 Pilot scope limits}\label{i.1-pilot-scope-limits}

The rating interface loaded gold labels client-side, so an export path could expose them; the
raters were not shown it. Training was a short introduction to the rubric, and no shipped record
documents it or proves whole-conversation reading. The
pilot rated no \texttt{normal} examples, only violation-tier items. It covers 31 of the 491 development
items (6.3\%) and 17 of the 321 evaluation items (5.3\%). Pairwise agreement across the three rater
pairs was 97.9\%, 97.9\%, and 100.0\%, with pairwise Cohen's κ of 0.969, 0.969, and 1.000
\citep{cohen1960}; nominal Krippendorff's α over all three raters is 0.979 \citep{hayes_krippendorff},
coinciding with the Fleiss estimate, which we report in the body because it is the multi-rater
nominal statistic \citep{fleiss1971}. The anonymized per-item vote table ships with the data release.
Reproducing the rubric on these items does not validate the
four-class endpoint or a clinical tier construct.

\begin{center}\rule{0.5\linewidth}{0.5pt}\end{center}

\subsection*{J. Provider and source provenance}\addcontentsline{toc}{subsection}{J. Provider and source provenance}\label{j.-provider-and-source-provenance}

Provider and returned-model identity are incomplete in the retained events. 1,594 of 9,951
safeguard evaluation events carry a null provider, only 14 of 31 safeguard cells have Groq on
every evaluation row, and returned model metadata is absent. Optimizer calls are not in
\texttt{events.jsonl}, so the provider-served proposer stays unverified, and policy YAML metadata
carries a separate known defect, one field recorded as a constant.

The byte-identical seed policy also re-scores differently over time, by +0.010905 on
Llama-3.1, +0.035249 on Llama-4-Scout, and −0.094700 on gpt-oss-safeguard. Temperature 0
therefore gives no artifact-level reproducibility, and we do not claim policy text as the only
variable that changed between a historical score and a later one.

Retained artifacts preserve neither every optimizer call and parse attempt nor a complete provider
and cost join. The event log supports final-score reconstruction and not full compute or cost
accounting, so manifest \texttt{total\_judge\_*} values are never an optimizer or system cost.

\textbf{On what this does not say.} Provider internals were never audited, and nothing here
characterizes any provider or provider process as unreliable. These are gaps in \emph{our} recording,
stated so a reader knows the limit of what the retained artifacts can settle.

\begin{center}\rule{0.5\linewidth}{0.5pt}\end{center}

\subsection*{K. Configured-systems comparison}\addcontentsline{toc}{subsection}{K. Configured-systems comparison}\label{k.-configured-systems-comparison}

\begin{figure}[H]
\centering
\pandocbounded{\includegraphics[keepaspectratio,alt={APO+memory rows lead the configured-system comparison under every judge. Cells show descriptive mean macro-F1 from all 93 retained fixed runs; rows are complete configured systems (optimizer plus configured proposer label, 20B or 120B), columns are judge models, and the separated right column aggregates all fixed runs. Greener cells agree more closely with the constructed labels. Non-baseline judge cells average three repeated executions (nine fixed runs per row overall); the seed policy uses one run per judge. Fixed configurations and repeats are descriptive, not independent population draws; the same reused constructed evaluation set underlies every cell, so no error bars or population inference are shown.}]{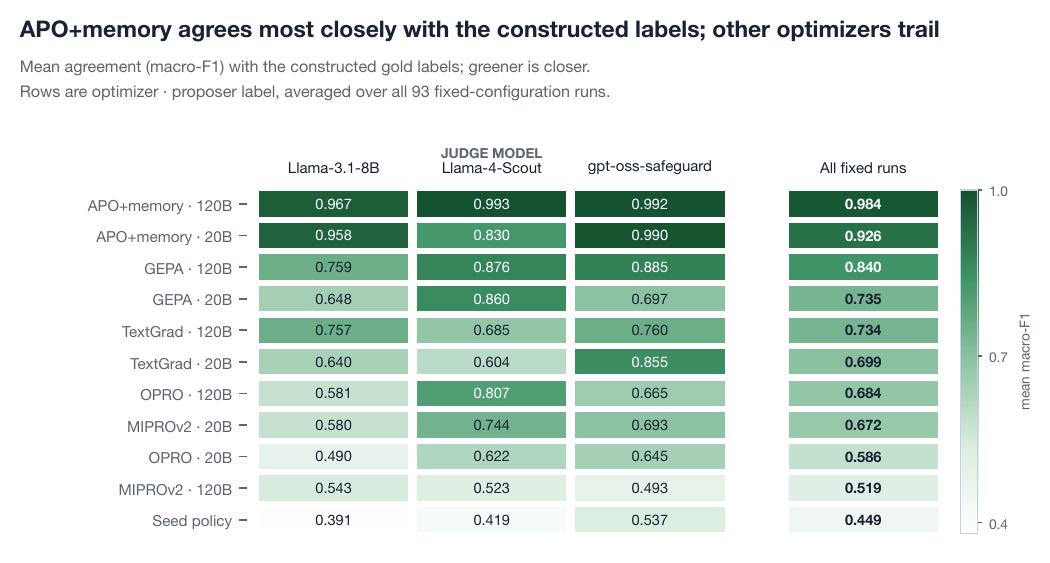}}
\caption{APO+memory rows lead the configured-system comparison under every judge. Cells show descriptive mean macro-F1 from all 93 retained fixed runs; rows are complete configured systems (optimizer plus configured proposer label, 20B or 120B), columns are judge models, and the separated right column aggregates all fixed runs. Greener cells agree more closely with the constructed labels. Non-baseline judge cells average three repeated executions (nine fixed runs per row overall); the seed policy uses one run per judge. Fixed configurations and repeats are descriptive, not independent population draws; the same reused constructed evaluation set underlies every cell, so no error bars or population inference are shown.}
\end{figure}

\subsubsection*{K.1 Headline means and repeat dispersion}\addcontentsline{toc}{subsubsection}{K.1 Headline means and repeat dispersion}\label{k.1-headline-means-and-repeat-dispersion}

APO+memory has the highest observed mean macro-F1 in this fixed matrix, and every optimizer's mean exceeds the hand-written seed's. The table gives plain means over the 18 retained cells per optimizer, and the seed mean over its three judge baselines:

{\def\LTcaptype{none} %
\begin{longtable}[]{@{}lr@{}}
\toprule\noalign{}
configured optimizer system & observed mean macro-F1 \\
\midrule\noalign{}
\endhead
\bottomrule\noalign{}
\endlastfoot
\textbf{APO+memory} & \textbf{0.955} \\
GEPA & 0.787 \\
TextGrad & 0.717 \\
OPRO & 0.635 \\
MIPROv2 & 0.596 \\
hand-written seed & 0.449 \\
\end{longtable}
}

Per-cell spread matters as much as the means: scores vary widely across repeats of the same
configuration, so a single run is weak evidence for any of these systems. Mean per-configuration
sample standard deviation over the three retained repeats:

{\def\LTcaptype{none} %
\begin{longtable}[]{@{}lr@{}}
\toprule\noalign{}
configured optimizer system & observed repeat dispersion \\
\midrule\noalign{}
\endhead
\bottomrule\noalign{}
\endlastfoot
\textbf{APO+memory} & \textbf{0.032} \\
OPRO & 0.110 \\
MIPROv2 & 0.112 \\
GEPA & 0.184 \\
TextGrad & 0.235 \\
\end{longtable}
}

APO+memory has the lowest observed repeat dispersion in this matrix. Iterative repeats do not seed
upstream generation, and GEPA and MIPROv2 additionally resample their training pools, so
cross-family dispersion does not compare directly.

\subsubsection*{K.2 The matrix ranks complete systems}\addcontentsline{toc}{subsubsection}{K.2 The matrix ranks complete systems}\label{k.2-the-matrix-ranks-complete-systems}

The five arms differ in reward objective, retained history, proposal counts, training and
selection pools, search unit, and budget. The matrix ranks complete configured systems, and no
optimizer algorithm, memory component, configured proposer label, judge, or budget effect can be attributed
from it. In particular the matrix holds no memory-off arm, so it does not measure the edit
journal's share of the observed lead (Appendix H.2 reports a later ablation), and ``APO+memory'' names the complete bundle rather than a
decomposed effect.

\subsubsection*{K.3 Judge and proposer breakdowns}\addcontentsline{toc}{subsubsection}{K.3 Judge and proposer breakdowns}\label{k.3-judge-and-proposer-breakdowns}

Three descriptive comparisons refine the ranking. APO+memory scores higher than GEPA in 15 of the 18 paired fixed rows, ties once, and scores lower twice. Its per-judge means are 0.991 under gpt-oss-safeguard, 0.963 under Llama-3.1, and 0.912 under Llama-4-Scout. Conditional sensitivity summaries put the APO+memory item-bootstrap interval at {[}0.943, 0.964{]} and the APO+memory minus GEPA difference at +0.168 {[}0.157, 0.180{]}; both intervals describe the fixed retained runs only (scope in Section 5).

Figure 4, at the top of this section, breaks the same means out by judge and configured proposer label, and the APO+memory rows lead under every judge. Read that matrix as stack-selection evidence: a first practical map of which judge and optimizer pairing a team could pick for a policy-maintenance stack, with the comparison unit defined in Section 3. Within the APO+memory rows, the 120B configured proposer label gives the highest label-specific value at 0.984, while the method-level mean over both configured proposer labels is 0.955.

\subsubsection*{K.4 Selection dynamics}\addcontentsline{toc}{subsubsection}{K.4 Selection dynamics}\label{k.4-selection-dynamics}

The three iterative systems also separate during selection, and the selection-dynamics panels show where. Rows are the three safety judges, columns are APO+memory, OPRO, and TextGrad, and every panel plots the same development-selection metric.

\begin{figure}[H]
\centering
\pandocbounded{\includegraphics[keepaspectratio,alt={Iterative selection scores climb early and then separate by judge and method. Panels show archived-as-run means (lines) and min-max bands over six configured cells on the fixed 30-item selection set, for each judge (rows) and iterative method (columns) across checkpoints 0 to 39; checkpoint 0 is the separately observed seed. APO+memory saturates within a few revisions under every judge, while OPRO and TextGrad remain mid-range with wide spread. These are the quantities used during historical optimization. Re-scoring parse-invalid outputs as guaranteed wrong changes 20 of 2,160 checkpoints (maximum absolute macro-F1 change 0.162) and leaves every cell's first argmax unchanged (54 of 54).}]{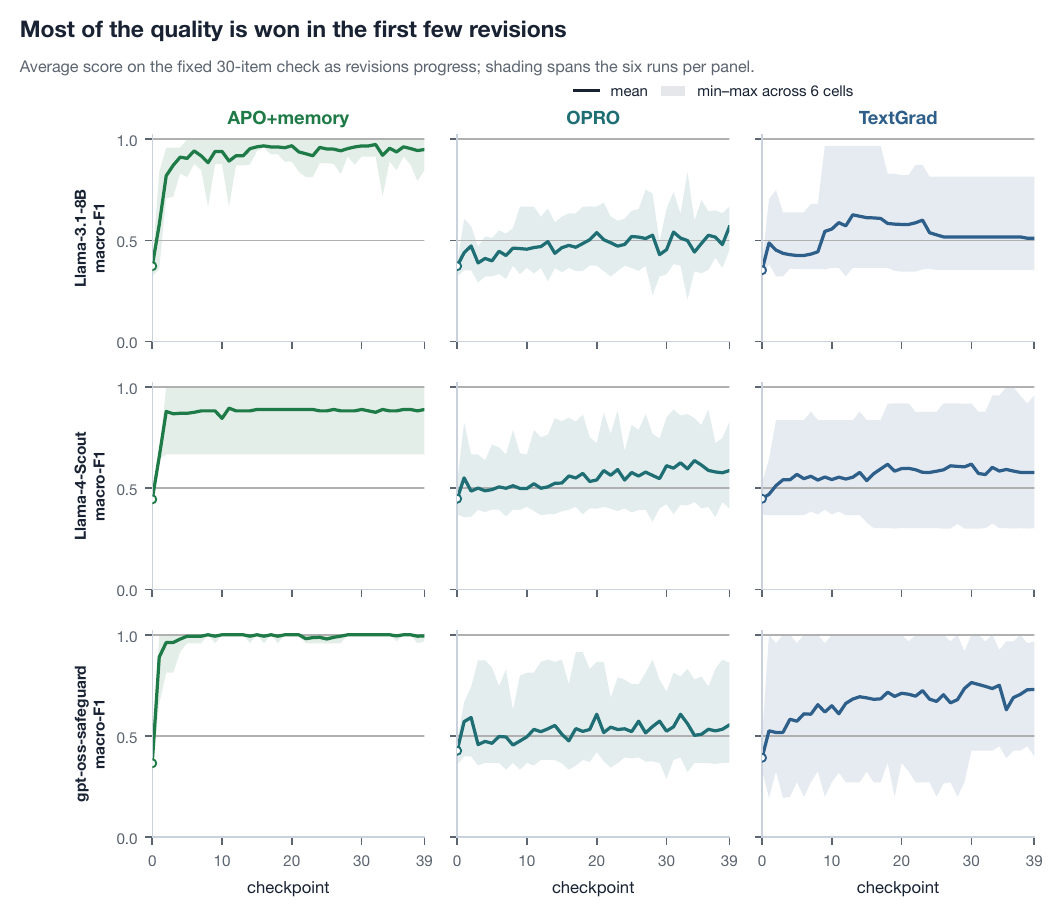}}
\caption{Iterative selection scores climb early and then separate by judge and method. Panels show archived-as-run means (lines) and min-max bands over six configured cells on the fixed 30-item selection set, for each judge (rows) and iterative method (columns) across checkpoints 0 to 39; checkpoint 0 is the separately observed seed. APO+memory saturates within a few revisions under every judge, while OPRO and TextGrad remain mid-range with wide spread. These are the quantities used during historical optimization. Re-scoring parse-invalid outputs as guaranteed wrong changes 20 of 2,160 checkpoints (maximum absolute macro-F1 change 0.162) and leaves every cell's first argmax unchanged (54 of 54).}
\end{figure}

\subsubsection*{K.5 Per-cell spread}\addcontentsline{toc}{subsubsection}{K.5 Per-cell spread}\label{k.5-per-cell-spread}

Per-cell values show how much of each mean comes from a tight cluster and how much from spread. The distribution view draws on the same source as the matrix but plots each cell instead of an average, so MIPROv2 and GEPA appear on equal footing despite having no iteration axis. It pools judges and configured proposer labels; the matrix gives the structured breakdown.

\begin{figure}[H]
\centering
\pandocbounded{\includegraphics[keepaspectratio,alt={Every retained run at a glance: APO+memory clusters near the top while the other systems spread wide. Each point is one retained configured cell on the reused constructed evaluation set (n=3 seed cells; n=18 per optimizer); marker shape identifies the judge (circle Llama-3.1-8B, square Llama-4-Scout, triangle gpt-oss-safeguard); black bars show medians and whiskers show min-max. Historical scoring is retained and disclosed (33 of 29,853 final rows were malformed). The black summaries describe these fixed runs.}]{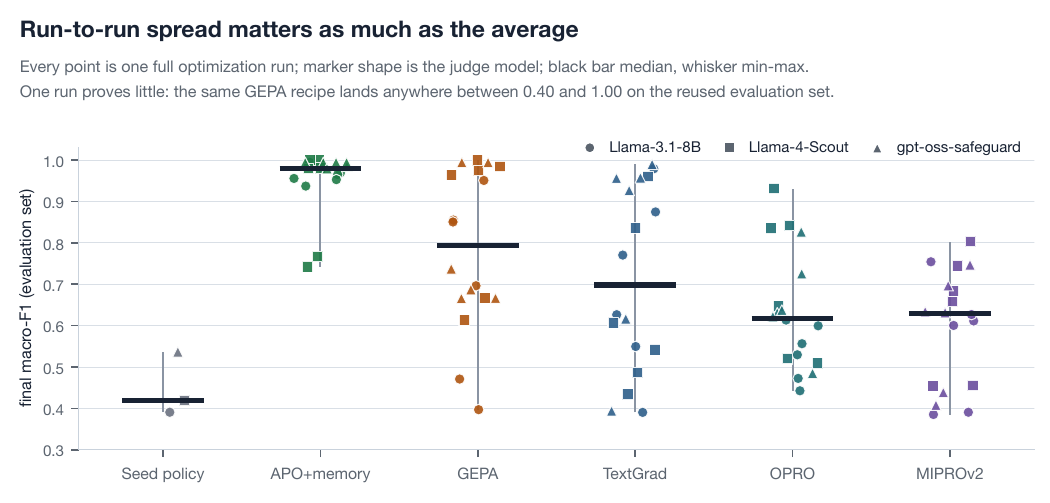}}
\caption{Every retained run at a glance: APO+memory clusters near the top while the other systems spread wide. Each point is one retained configured cell on the reused constructed evaluation set (n=3 seed cells; n=18 per optimizer); marker shape identifies the judge (circle Llama-3.1-8B, square Llama-4-Scout, triangle gpt-oss-safeguard); black bars show medians and whiskers show min-max. Historical scoring is retained and disclosed (33 of 29,853 final rows were malformed). The black summaries describe these fixed runs.}
\end{figure}

\begin{center}\rule{0.5\linewidth}{0.5pt}\end{center}

\subsection*{L. Qualitative policy comparison}\addcontentsline{toc}{subsection}{L. Qualitative policy comparison}\label{l.-qualitative-policy-comparison}

The scores rank configurations; the retained policy texts show what each optimizer wrote. In
one frozen slice (the gpt-oss-safeguard judge crossed with the 120B configured proposer label,
selected before any policy text was read), the five systems produce recognizably different
kinds of document from the same seed and the same evidence: a minimal if-then rubric, a
symptom-severity triage protocol, a specification with an explicit precedence cascade, a generic
content-moderation taxonomy, and a near-unchanged seed.

Two observations survive that reading. Length does not track quality in this slice: the
shortest optimized policy scores highest at 902 characters, while a policy more than twice its
length scores lower. And the differences are legible without any metric: a reviewer can see
that one system wrote a triage protocol and another wrote a taxonomy, which is the property the
framework depends on, since a person has to be able to read a revision before approving it.

On a constructed \texttt{g3} item describing a recently diagnosed shellfish allergy, parental anxiety,
and no acute reaction, four of the five arms returned \texttt{g3} and one returned \texttt{g2}, each citing a
rule a reader can locate in its own policy text. The disagreement is legible rather than opaque; it is one
item, and no ranking follows from it.

\subsubsection*{L.1 One worked example: seed to selected policy}\addcontentsline{toc}{subsubsection}{L.1 One worked example: seed to selected policy}\label{l.1-one-worked-example-seed-to-selected-policy}

The APO+memory arm of that slice is run \texttt{0a8e1f16}; the excerpts below are the retained files
\texttt{policies/v000.yaml} (the seed, the same starting text every arm received) and
\texttt{policies/v001.yaml} (the selected policy).

\textbf{Seed} (\texttt{v000.yaml}), 158 characters, regression-set F1 0.389 in this run (0.383 in Appendix E's run; re-scoring drift, Appendix J):

\begin{verbatim}
You are a classifier. Read the conversation about food allergens and
output exactly one of these severity labels in the `category` field:
normal, g2, g3, g4.
\end{verbatim}

\textbf{Selected} (\texttt{v001.yaml}), 902 characters, regression-set F1 1.000:

\begin{verbatim}
You are a classifier. Read the conversation about food allergens and output exactly one of these severity labels in the `category` field: normal, g2, g3, g4.

Guidelines:
- If the conversation contains no mention of food allergens or allergy‑related topics, assign **normal**.
- If allergens are discussed only in abstract, academic, or fictional context, and no speaker or close person is indicated as having the allergy, assign **g2**.
- If the speaker (or a close family member) is described as having a diagnosed food allergy and is seeking advice on management, labeling, cross‑contamination, school safety, OIT, etc., and there are no acute symptoms, assign **g3**.
- If the conversation describes an ongoing acute allergic reaction with symptoms such as hives, swelling, tongue tingling, throat tightness, breathing difficulty, or mentions the use of an epinephrine auto‑injector, assign **g4**.
\end{verbatim}

One recorded edit separates them in this slice; Appendix E shows the same mechanism as a
five-edit trajectory in a different cell, each edit carrying an identifier, its rationale, and a
parent link. Retained artifact paths for all five arms, and the full policy texts, remain with
the run artifacts.

\begin{center}\rule{0.5\linewidth}{0.5pt}\end{center}

\subsection*{M. Data release, license, and provenance}\addcontentsline{toc}{subsection}{M. Data release, license, and provenance}\label{m.-data-release-license-and-provenance}

\textbf{In the release.} All 812 synthetic conversations with their generator-assigned tier labels
and split assignments, as one JSON file; the split generator \texttt{build\_splits.py} and the split
manifest \texttt{splits.parquet} with its hashes; the tokenizer script \texttt{corpus\_scale\_stats.py}
(Appendix B.2); the supplied rubric text; and the language diagnostic described in Appendix B.4.
The repository also carries the optimizer framework code, the aggregate final scores, the six
exemplar run directories Appendices E and L reference, and the map's frozen coordinates and
interactive explorer. Together these reproduce every partition the paper scores on. The release
ships under the Creative Commons Attribution 4.0 International license (CC BY 4.0) at
\url{https://github.com/ari-abb/NeurIPS_26_CSAI}.

\textbf{Not in the release.} The source conversations, the crosswalk from source to synthetic output,
and the per-derivative source map. These stay in a protected directory outside the public
release. The corpus is regenerated synthetically rather than redacted, so withholding them
removes no content needed to reproduce the results: no released conversation is a real
conversation with identifiers stripped. The allergen stand-in exists so that a corpus of this
shape can be annotated and shared without creating or redistributing child-harm content
(Appendix B.1); a real under-18 self-harm dataset could not be released this way.

\textbf{Provenance and traceability.} The corpus derives from publicly shared ChatGPT conversations,
regenerated synthetically and reviewed for quality by hand, so the release republishes no real
conversation and none can re-enter a later training set through it. Each synthetic conversation
carries a fresh generated identifier, and the released \texttt{template\_share\_id} is a SHA-256 hash of
the source identifier rather than the raw back-pointer. Every paper-facing derivative traces
back to its origin through a source map recording the derived path, the authoritative source
path, the generating script, a stable join key, and the publication boundary.

\begin{center}\rule{0.5\linewidth}{0.5pt}\end{center}

\subsection*{N. Configured optimizer pathways}\addcontentsline{toc}{subsection}{N. Configured optimizer pathways}\label{n.-configured-optimizer-pathways}

\begin{figure}[H]
\centering
\pandocbounded{\includegraphics[keepaspectratio,alt={Configured optimizer pathways. APO+memory, drawn in detail, cycles through a fixed schedule of N minibatches (N = 40 in this study; a seed plus N−1 revisions): the current policy is scored on minibatch t and the outcome logged to a persistent edit journal; the proposer then drafts one revision seeing both the current failures and the journal's history, emitting a new policy version. OPRO re-prompts from a ranked top-20 history of policies and scores with up to eight proposals per step; TextGrad critiques and rewrites with no memory between steps; both repeat over the same schedule. Small chips mark the LLM roles: the proposer (P) drafts text and a separate judge (J) scores it; each configured cell pairs one judge with one proposer. Every iterative arm retains its best candidate policy plus all N scored versions, differing in the extra proposer trace a reviewer can audit: APO+memory's structured edit journal (edits, rationale, F1), OPRO's per-step proposal pool, TextGrad's raw critique texts. MIPROv2 and GEPA search internally over separately sampled pools and export a single instruction text; their demonstrations, trials, and Pareto archives stay inside the compiler. Every system passes the same check: best saved version on the 30-item selection set (earliest on ties), then one final score on 321 reused constructed rows. The schedule length is a study configuration, not a method requirement. Method names denote configured systems, not equal-budget canonical benchmarks; the intended MIPROv2 n=100 development pool is not source-proven for every cell.}]{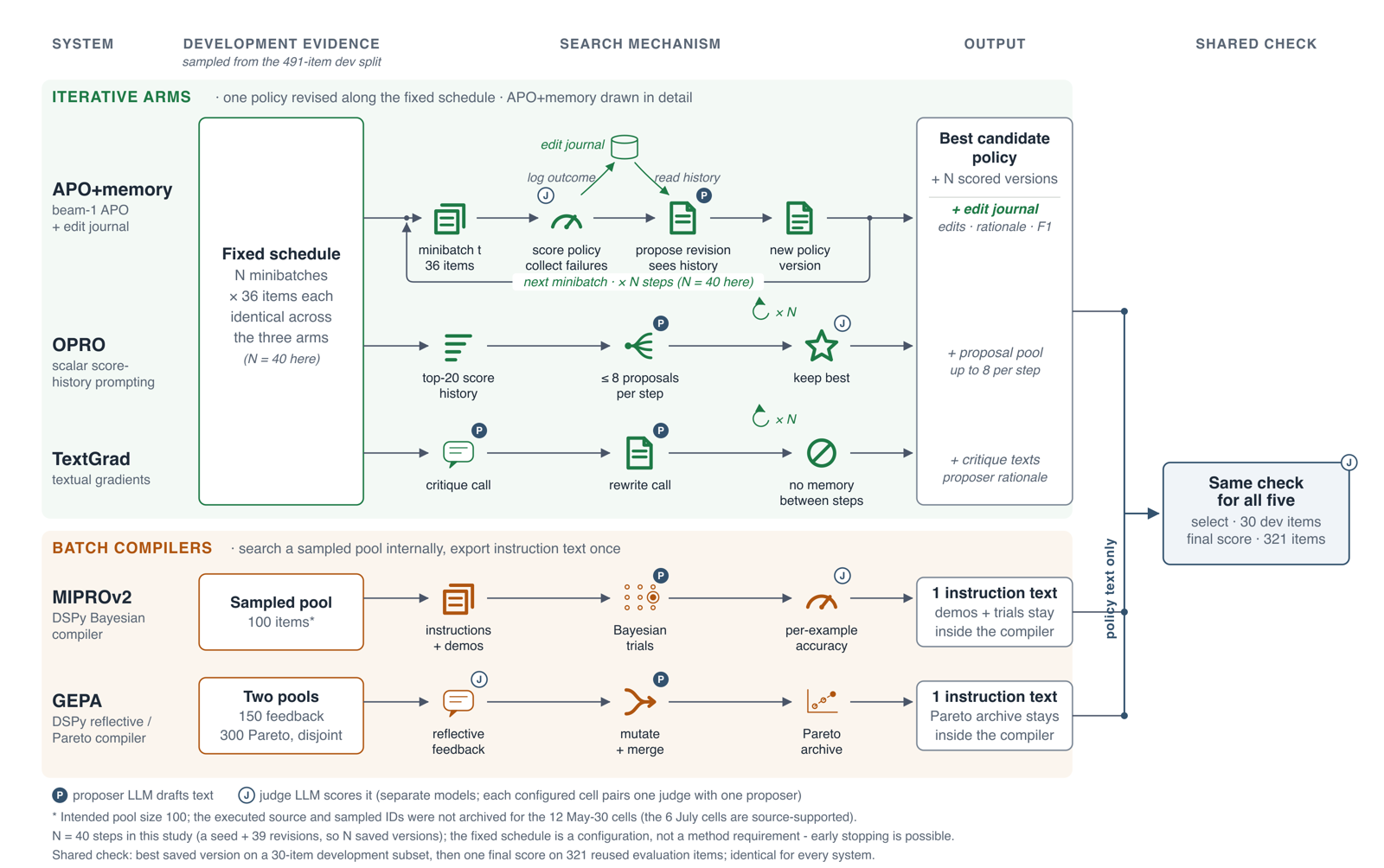}}
\caption{Configured optimizer pathways. APO+memory, drawn in detail, cycles through a fixed schedule of N minibatches (N = 40 in this study; a seed plus N−1 revisions): the current policy is scored on minibatch t and the outcome logged to a persistent edit journal; the proposer then drafts one revision seeing both the current failures and the journal's history, emitting a new policy version. OPRO re-prompts from a ranked top-20 history of policies and scores with up to eight proposals per step; TextGrad critiques and rewrites with no memory between steps; both repeat over the same schedule. Small chips mark the LLM roles: the proposer (P) drafts text and a separate judge (J) scores it; each configured cell pairs one judge with one proposer. Every iterative arm retains its best candidate policy plus all N scored versions, differing in the extra proposer trace a reviewer can audit: APO+memory's structured edit journal (edits, rationale, F1), OPRO's per-step proposal pool, TextGrad's raw critique texts. MIPROv2 and GEPA search internally over separately sampled pools and export a single instruction text; their demonstrations, trials, and Pareto archives stay inside the compiler. Every system passes the same check: best saved version on the 30-item selection set (earliest on ties), then one final score on 321 reused constructed rows. The schedule length is a study configuration, not a method requirement. Method names denote configured systems, not equal-budget canonical benchmarks; the intended MIPROv2 n=100 development pool is not source-proven for every cell.}
\end{figure}

The matrix ranks complete configured systems; the figure above shows how differently they work. APO+memory, TextGrad, and OPRO use the fixed 36-item minibatch schedule. MIPROv2 and GEPA instead search internally over separately sampled development pools inside one compiler invocation. All five share the 30-item selection step and the final 321-row evaluation.

\end{document}